\documentclass[conf]{new-aiaa}

\usepackage[utf8]{inputenc}
\usepackage{amsmath}

\usepackage{amssymb,amsfonts}
\usepackage{graphicx}
\usepackage{booktabs}
\usepackage{algorithm}
\usepackage{algorithmic}
\usepackage{subcaption}
\usepackage{microtype}
\usepackage{comment}
\usepackage{xcolor}
\usepackage{longtable}
\usepackage{tikz}
\usetikzlibrary{shapes.geometric, arrows.meta, positioning, calc, fit}

\title{Quantum-Inspired Optimization for Heterogeneous Drone Swarm Allocation in Complex Mountainous Terrain}

\author{Anoop A\footnote{Optimization Developer.},  Aditya Singh\footnote{VP of Business}, Abhishek Chopra\footnote{Chief Executive Officer and Chief Scientific Officer.} Rut Lineswala\footnote{Chief Technology Officer}, and Kandula Eswara Sai Kumar\footnote{Principal Optimization Scientist, eswara.sai@bqpsim.com},}
\affil{BosonQ Psi Corp., Syracuse, New York, 13202, USA}

\begin{document}

\maketitle

\begin{abstract}
Coordinated deployment of heterogeneous uncrewed aerial vehicle (UAV) swarms for suppression of enemy air defenses (SEAD) requires solving two tightly coupled problems: generating terrain-masked flight trajectories through mountainous topography and allocating differentiated weapon payloads under probabilistic attrition and inventory limits. This paper presents an end-to-end mission planning architecture that integrates digital elevation model (DEM) ingestion, high-dimensional vectorized 3D pathfinding with line-of-sight smoothing, and parallel multi-objective swarm allocation. The operational environment models a contested mountainous region characterized by extreme topographic relief, multiple strategic ground installations, and overlapping surface-to-air missile (SAM) threat envelopes. We formulate the joint problem of terrain-masked 3D waypoint navigation and heterogeneous payload allocation across kinetic strike munitions, active electronic warfare decoy jammers, and armed reconnaissance micro-munitions. Trajectory generation is accelerated via vectorized NumPy grid pre-computation and threat-constrained any-angle smoothing, while allocation optimization is performed using the Quantum-Inspired Evolutionary Optimization (QIEO) algorithm within BQPhy's QuantumNow solver. In an operational scenario spanning $27.5\text{ km} \times 16.7\text{ km} \times 2.4\text{ km}$, the framework resolves full end-to-end planning in under 140 seconds on standard multi-core hardware. The pathfinder discovers terrain-masked ingress corridors that bypass SAM radar envelopes, allowing the QIEO solver to eliminate unnecessary decoy expenditure, deploy a lean wave of 15 platforms (10 strike and 5 reconnaissance assets), and achieve 100\% target destruction with zero platform attrition.
\end{abstract}

\section*{Nomenclature}
{\renewcommand\arraystretch{1.05}
\begin{longtable}{@{}p{0.18\textwidth}@{\hspace{8pt}}p{0.02\textwidth}@{\hspace{8pt}}p{0.74\textwidth}@{}}
$A^*$ & = & Heuristic discrete graph search algorithm \\
$\mathbf{B}$ & = & 3D binary lattice representing terrain collisions and physical mast cores \\
$C_k$ & = & Unit resource cost of platform type $k$, credits \\
$D_k$ & = & Terminal warhead damage payload delivered by platform type $k$, HP \\
$d_{\text{crit}}$ & = & Minimum Euclidean distance to closest critical waypoint or SAM boundary, m \\
$H_j^{\text{init}}, H_j^{\text{final}}$ & = & Initial and post-engagement target health pools, HP \\
$h(u, v)$ & = & Admissible Euclidean heuristic distance between nodes $u$ and $v$ \\
$\mathcal{J}(\mathbf{X})$ & = & Multi-objective mission optimization payoff function, units \\
$K$ & = & Number of active enemy Surface-to-Air Missile installations ($K = 2$) \\
$M$ & = & Number of targeted strategic enemy defense bases ($M = 6$) \\
$N_{\text{decoy}, k}$ & = & Number of active RF decoy jammers operating within SAM envelope $k$ \\
$N_k^{\text{dispatched}}$ & = & Total count of platforms of classification $k$ dispatched in the swarm \\
$N_k^{\max}$ & = & Maximum allowable inventory bound for platform classification $k$ \\
$\mathbf{p}_d(t)$ & = & Three-dimensional Cartesian position vector of drone $d$ at time $t$, m \\
$\mathbf{p}_k^{\text{SAM}}$ & = & Three-dimensional Cartesian position vector of SAM installation $k$, m \\
$\mathbf{p}_j^{\text{tgt}}$ & = & Three-dimensional Cartesian position vector of target installation $j$, m \\
$q_i$ & = & Quantum-inspired bit (Q-bit) pair $(\alpha_i, \beta_i)$ \\
$R_k$ & = & Spherical engagement and radar tracking radius of SAM battery $k$, m \\
$R_{\text{earth}}$ & = & Mean spherical radius of the Earth ($6,371,000.0\text{ m}$) \\
$S_j, D_j, R_j$ & = & Dispatched counts of Strike, Decoy, and Reconnaissance UAVs to target $j$ \\
$S_{\max}, D_{\max}, R_{\max}$ & = & Available inventory bounds per platform classification ($10$ each) \\
$T(x, y)$ & = & Continuous digital elevation surface model, m MSL \\
$U(\Delta \theta)$ & = & Quantum rotation gate operator \\
$v_k$ & = & Nominal cruising flight speed of platform classification $k$, m/s \\
$V_j$ & = & Strategic tactical value coefficient of target installation $j$ \\
$W_{\text{grid}}, H_{\text{grid}}$ & = & Projected width and height dimensions of operational theater, m \\
$w_{\text{pen}}$ & = & Linear penalty weight coefficient for exceeding platform inventory bounds \\
$w_{\text{threat}}$ & = & Scaling penalty weight for entering radar threat zones during pathfinding \\
$\mathbf{X}$ & = & Discrete integer allocation decision vector, $\mathbf{X} \in \mathbb{Z}_{\ge 0}^{18}$ \\
$\mathbf{Z}_{\text{DEM}}$ & = & Discrete raw geographic elevation raster matrix \\
$\delta_{\text{clearance}}$ & = & Minimum above-ground-level (AGL) terrain safety clearance ($25.0\text{ m}$) \\
$\Delta t$ & = & Adaptive event-driven simulation integration timestep, s \\
$\eta_{\text{decoy}}$ & = & Fractional radar lethality attenuation factor per decoy jammer ($0.40$) \\
$\theta$ & = & Base rotation angle magnitude parameter for quantum evolutionary gate update, rad \\
$\lambda_k, \lambda_k^{\text{eff}}$ & = & Baseline and jamming-attenuated attrition lethality rates of SAM site $k$, HP/s \\
$\mathbf{\Phi}$ & = & 3D precomputed soft threat penalty tensor, cost units \\
$\Omega_k$ & = & Spherical 3D radar tracking and engagement zone of SAM site $k$ \\
\end{longtable}
\addtocounter{table}{-1}}

\section{Introduction and Literature Review}

Modern integrated air defense systems (IADS) combining early warning radar networks, automated command batteries, and long-range surface-to-air missile (SAM) installations present formidable anti-access/area-denial (A2/AD) perimeters. Against dense, layered air defense networks, conventional uncoordinated strike packages and high-value crewed combat aircraft face prohibitive attrition rates. Consequently, contemporary operational doctrines emphasize the deployment of Collaborative Combat Aircraft (CCA) and low-cost, attritable uncrewed aerial vehicle (UAV) swarms to conduct Suppression and Destruction of Enemy Air Defenses (SEAD/DEAD) missions. Modern multi-axis saturation doctrines rely on synchronizing complementary, specialized platform roles to overwhelm hostile defensive positions: active radio-frequency (RF) decoy jammers that penetrate radar boundaries to degrade hostile fire control; armed reconnaissance micro-munitions that cruise at high speeds to refine target coordinates and deliver secondary precision strikes; and kinetic loitering munitions that exploit suppressed corridors to eliminate high-value command bunkers, radar hubs, and logistics depots.

Operating such heterogeneous swarms in alpine and complex mountainous topography introduces steep operational trade-offs. Dramatic elevation gradients, jagged ridges, and deep gorges create severe ground-impact hazards and impose strict climb and descent rate limits on autonomous aircraft. Simultaneously, rugged topography creates extensive non-line-of-sight (NLOS) occlusions and deep radar shadow zones. Low-altitude flight along natural valley defilades provides terrain masking, protecting aircraft from hostile radar detection and missile engagement. This physical reality creates a fundamental coupling between trajectory planning and swarm allocation: generating terrain-masked 3D paths cannot be solved in isolation from heterogeneous weapon-target allocation. If an automated pathfinder identifies a low-altitude ingress corridor shielded by mountain ridges that bypasses hostile radar coverage, dispatching costly electronic warfare decoy jammers along that route is an unnecessary waste of resources. Conversely, if high terrain forces an ingress route through exposed radar envelopes, intensive electronic jamming becomes mandatory to suppress missile fire-control radars and prevent catastrophic swarm losses.

Trajectory generation in complex 3D environments has been widely studied across discrete graph search, any-angle geometric search, sampling-based algorithms, and numerical optimal control. Discrete grid-search algorithms, beginning with the classic $A^*$ formulation by Hart et al.~\cite{hart1968formal}, provide resolution completeness and cost optimality on discretized lattices and have been extended to 3D terrain-following and threat-avoidance by Bogdanovi{\'c} and Stojkovi{\'c}~\cite{szczerba2000robust}. However, fixed voxel lattices induce artificial directional constraints that cause metric path distortion. To mitigate grid bias without continuous optimization overhead, Nash et al.~\cite{nash2007theta} introduced Theta$^*$, which evaluates line-of-sight visibility between non-adjacent parent nodes to generate direct any-angle chords. Sampling-based planners like RRT$^*$ by Karaman and Frazzoli~\cite{karaman2011sampling} and Informed RRT$^*$ by Gammell et al.~\cite{gammell2014informed} excel in high-dimensional continuous state spaces, but their stochastic nature exhibits high runtime variance and slow convergence when threading narrow mountain passes. Evolutionary and heuristic path planners, such as the parallel genetic algorithms formulated by Roberge et al.~\cite{roberge2013comparison}, demonstrate fast convergence in complex 3D environments, while Zabarankin et al.~\cite{zabarankin2006aircraft} have established risk-path algorithms that balance exposure against flight distance.

Concurrently, the allocation of offensive platforms across dispersed targets builds on the classic Weapon-Target Assignment (WTA) problem, which is NP-complete by Lloyd and Witsenhausen~\cite{lloyd1986weapons}. Exact methods, such as integer linear programming and branch-and-bound schemes investigated by Ahuja et al.~\cite{ahuja2007exact}, guarantee global optimality but scale exponentially with swarm size and target count. Consequently, heuristic and metaheuristic approaches dominate cooperative tactical assignment: Schumacher et al.~\cite{schumacher2004optimization} investigated collaborative UAV target assignment; Lee et al.~\cite{lee2003efficiently} demonstrated genetic algorithms for general WTA; Kivelevitch and Cohen~\cite{bellingham2003multi} developed cooperative genetic algorithms for aerospace strike allocation; and Sujit and Beard~\cite{manathara2011multiple} examined multi-UAV cooperative exploration. Recent military frameworks from the U.S. Air Force~\cite{usaf2023acp} highlight the need for adaptive autonomous collaborative platforms. Nevertheless, standard WTA formulations model engagement using static, scalar kill probabilities, neglecting dynamic 3D spatial ingress paths, altitude-dependent radar line-of-sight, and real-time electronic countermeasure attenuation.

To resolve high-dimensional non-convex combinatorial optimization problems without suffering from premature convergence or getting trapped in local minima, quantum-inspired evolutionary algorithms (QIEA) were pioneered by Han and Kim~\cite{han2002quantum}. By encoding probabilistic candidate states within quantum-inspired bit (Q-bit) amplitudes and driving population updates via quantum rotation gates, QIEAs maintain robust population diversity with smaller population sizes than classical genetic algorithms, as surveyed by Zhang~\cite{zhang2011quantum}. Building on these foundations, Kumar et al.~\cite{QIEO}  developed and benchmarked GPU-accelerated Quantum-Inspired Evolutionary Optimization (QIEO) algorithms, demonstrating substantial scalability advantages on complex non-convex combinatorial domains. This algorithm forms the optimization engine of the QuantumNow solver within BQPhy simulation suite~\cite{BQPhy}.

The absence of an end-to-end framework coupling real-world digital elevation models, vectorized 3D radar-masked pathfinding, and quantum-inspired discrete allocation has forced mission planners to decouple trajectory routing from weapon allocation, leading to either severe swarm attrition or massive over-expenditure of scarce electronic assets. To overcome this limitation, this paper proposes an integrated end-to-end mission planning architecture that couples equirectangular projection of continuous WGS-84 DEM rasters, vectorized 3D NumPy blockage and threat-cost tensor precomputation, 26-connectivity $A^*$ pathfinding, and threat-constrained modified Theta$^*$ ray marching that eliminates stair-stepping without penetrating SAM envelopes. Furthermore, we develop an operational combat simulation that dynamically models distance-dependent SAM lethality, radio-frequency decoy-jamming attenuation, heterogeneous UAV speeds and warhead yields, and event-driven adaptive time-stepping. Finally, we formulate and solve the discrete multi-objective swarm allocation problem using the QIEO algorithm within BQPhy's QuantumNow solver, demonstrating that terrain-masked ingress corridors enable the optimizer to eliminate redundant expenditure on electronic decoys. 

\section{Operational Environment and Problem Formulation}

\subsection{Geographic Theater, Digital Elevation, and Threat Kinematics}

The operational theater $\mathcal{G}$ is defined by a geographic bounding box in the World Geodetic System 1984 (WGS-84) datum:
\begin{equation}
    \mathcal{G} = \left\{ (\phi, \lambda) \in \mathbb{R}^2 \;\middle|\; \phi_{\min} \le \phi \le \phi_{\max}, \; \lambda_{\min} \le \lambda \le \lambda_{\max} \right\}
\end{equation}
where $\phi$ denotes latitude, $\lambda$ denotes longitude, and the operational flight altitude ceiling is bounded by $z_{\max} = 2400.0\text{ m}$ above mean sea level (MSL). For the Northern Kashmir engagement scenario examined herein, latitudes span $\phi \in [34.45^\circ\text{N}, 34.60^\circ\text{N}]$ and longitudes span $\lambda \in [73.90^\circ\text{E}, 74.20^\circ\text{E}]$. To support Cartesian pathfinding and kinetic integration, geographic coordinates are projected into an equirectangular metric reference frame $(\mathcal{X}, \mathcal{Y}, \mathcal{Z})$ centered at $(\phi_{\min}, \lambda_{\min}, 0)$:
\begin{equation}
    H_{\text{grid}} = R_{\text{earth}} \cdot (\phi_{\max} - \phi_{\min}) \cdot \frac{\pi}{180^\circ}
\end{equation}
\begin{equation}
    W_{\text{grid}} = R_{\text{earth}} \cdot (\lambda_{\max} - \lambda_{\min}) \cdot \frac{\pi}{180^\circ} \cdot \cos\left( \bar{\phi} \cdot \frac{\pi}{180^\circ} \right)
\end{equation}
where $R_{\text{earth}} = 6,371,000.0\text{ m}$ is the mean radius of the Earth, and $\bar{\phi} = (\phi_{\min} + \phi_{\max})/2 = 34.525^\circ\text{N}$ is the reference mid-latitude. For the evaluated coordinates, the projected theater spans $W_{\text{grid}} \approx 27,483.3\text{ m}$ and $H_{\text{grid}} \approx 16,679.2\text{ m}$. The projection mapping $\Pi: (\phi, \lambda) \mapsto (x, y)$ is given by:
\begin{equation}
    x = W_{\text{grid}} \left( \frac{\lambda - \lambda_{\min}}{\lambda_{\max} - \lambda_{\min}} \right), \quad y = H_{\text{grid}} \left( \frac{\phi - \phi_{\min}}{\phi_{\max} - \phi_{\min}} \right)
\end{equation}

Terrain elevation is ingested from a discrete raw digital elevation model raster $\mathbf{Z}_{\text{DEM}} \in \mathbb{R}^{N_{\text{lat}} \times N_{\text{lon}}}$. Continuous elevation across metric coordinates is evaluated via bilinear interpolation:
\begin{equation}
    T(x, y) = \text{BilinearInterp}\left( \mathbf{Z}_{\text{DEM}}, \; \Pi^{-1}(x, y) \right)
\end{equation}
Flight trajectories must strictly preserve a minimum above-ground-level (AGL) terrain safety clearance $\delta_{\text{clearance}} = 25.0\text{ m}$. For any instantaneous platform position $\mathbf{p}_d(t) = [x_d(t), y_d(t), z_d(t)]^T$, the kinematic flight envelope requires:
\begin{equation}
    z_d(t) \ge T(x_d(t), y_d(t)) + \delta_{\text{clearance}}
\end{equation}

\begin{figure}[htbp]
\centering
\includegraphics[width=0.82\linewidth]{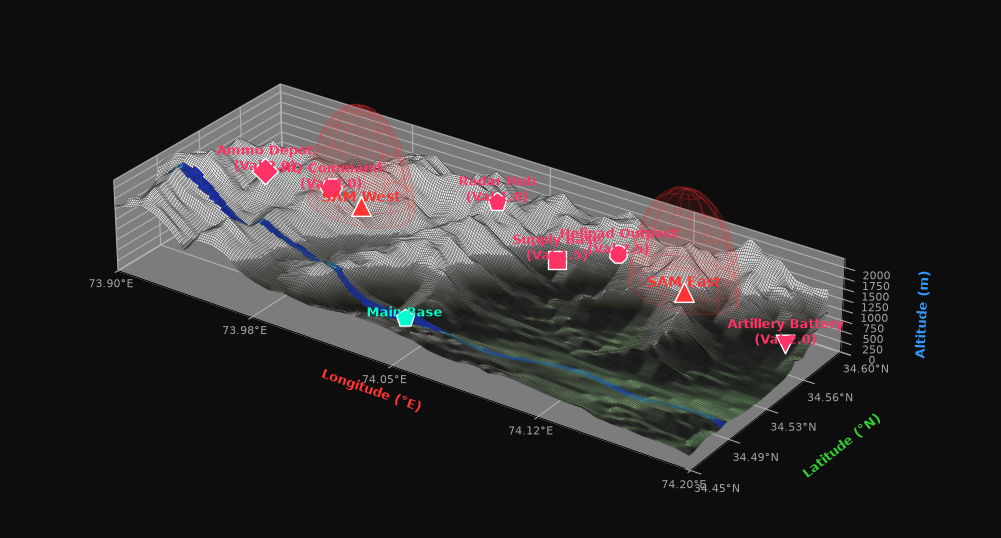}
\caption{Tactical wargaming theater overview depicting the staging base, SAM radar threat domes, and strategic target installations across rugged alpine terrain.}
\label{fig:theater_map}
\end{figure}

The theater contains $M = 6$ strategic enemy installations located at coordinates $\mathbf{p}_j^{\text{tgt}} = [x_j^{\text{tgt}}, y_j^{\text{tgt}}, z_j^{\text{tgt}}]^T$, each possessing an initial structural health pool $H_j^{\text{init}}$ and strategic tactical value coefficient $V_j$. The defending force protects these bases using $K = 2$ Surface-to-Air Missile (SAM) installations located at $\mathbf{p}_k^{\text{SAM}} = [x_k^{\text{SAM}}, y_k^{\text{SAM}}, z_k^{\text{SAM}}]^T$, each possessing an active radar tracking and engagement sphere $\Omega_k$:
\begin{equation}
    \Omega_k = \left\{ \mathbf{p} \in \mathbb{R}^3 \;\middle|\; \|\mathbf{p} - \mathbf{p}_k^{\text{SAM}}\| \le R_k \right\}
\end{equation}
where $R_k = 2500.0\text{ m}$ is the spherical engagement radius. To guide the pathfinder away from radar exposure, SAM sites induce a continuous 3D soft threat cost field:
\begin{equation}
    \Phi(x, y, z) = \sum_{k=1}^K \max\left(0, \; 1 - \frac{\|\mathbf{p} - \mathbf{p}_k^{\text{SAM}}\|}{R_k} \right)^2
\end{equation}
which quadratically penalizes trajectories inside $\Omega_k$ and evaluates to zero outside radar range. Figure~\ref{fig:theater_map} illustrates the three-dimensional terrain topography, staging base, SAM radar domes, and strategic target installations.

\subsection{Swarm Kinetics, Electronic Attack, and Multi-Objective Problem Formulation}

The attacking force operates a heterogeneous inventory of attritable UAVs divided into three specialized tactical classifications $k \in \{\text{Strike}, \text{Decoy}, \text{Recon}\}$. Kinetic strike loitering munitions cruise at nominal speed $v_{\text{strike}} = 20.0\text{ m/s}$, deliver high-explosive terminal warheads of $D_{\text{strike}} = 35.0\text{ HP}$, and carry a unit resource cost of $C_{\text{strike}} = 10\text{ credits}$. Active decoy stand-in jammers cruise at $v_{\text{decoy}} = 35.0\text{ m/s}$, carry high-power RF electronic warfare payloads producing $D_{\text{decoy}} = 0.0\text{ HP}$ kinetic damage, and carry a unit cost of $C_{\text{decoy}} = 6\text{ credits}$. Armed reconnaissance micro-munitions cruise at high speed $v_{\text{recon}} = 50.0\text{ m/s}$ ($2.5\times$ faster than strike platforms), deliver secondary precision payloads of $D_{\text{recon}} = 15.0\text{ HP}$, and carry a unit cost of $C_{\text{recon}} = 4\text{ credits}$.

When aircraft penetrate an active SAM engagement volume $\Omega_k$, the battery inflicts probabilistic attrition modeled as continuous damage per unit exposure time. The baseline attrition lethality rate of battery $k$ is $\lambda_k$ (HP/s). When active decoy jammers operate within $\Omega_k$, electronic jamming suppresses tracking and fire-control sensors, attenuating radar lethality according to:
\begin{equation}
    \lambda_k^{\text{eff}}(t) = \lambda_k \cdot (1 - \eta_{\text{decoy}})^{N_{\text{decoy}, k}(t)}
\end{equation}
where $\eta_{\text{decoy}} = 0.40$ represents the fractional attenuation factor per active decoy, and $N_{\text{decoy}, k}(t)$ denotes the count of operational decoys present within $\Omega_k$ at time $t$. The instantaneous attrition rate experienced by an individual drone $d$ at position $\mathbf{p}_d(t)$ is given by:
\begin{equation}
    \frac{d h_d(t)}{dt} = - \sum_{k=1}^K \mathbb{I}\left( \mathbf{p}_d(t) \in \Omega_k \right) \cdot \lambda_k^{\text{eff}}(t)
\end{equation}
where $\mathbb{I}(\cdot)$ is the indicator function. If platform health depletes to $h_d(t) \le 0$, the aircraft is destroyed and fails to deliver its terminal payload.

Surviving platforms that reach their designated target installation $j$ deliver their terminal warhead payloads, reducing the target's residual health pool:
\begin{equation}
    H_j^{\text{final}} = \max\left(0, \; H_j^{\text{init}} - \sum_{d \in \mathcal{A}_j^{\text{surv}}} D_k(d) \right)
\end{equation}
where $\mathcal{A}_j^{\text{surv}}$ denotes the set of surviving platforms allocated to base $j$. The swarm allocation problem is governed by a discrete decision vector $\mathbf{X} \in \mathbb{Z}_{\ge 0}^{3M}$:
\begin{equation}
    \mathbf{X} = [S_1, D_1, R_1, \; S_2, D_2, R_2, \; \dots, \; S_M, D_M, R_M]^T
\end{equation}
where $S_j, D_j, R_j$ represent the integer counts of Strike, Decoy, and Reconnaissance UAVs assigned to target installation $j \in \{1, \dots, M\}$.

The multi-objective optimization objective maximizes enemy strategic damage, minimizes expended swarm procurement credits, and penalizes inventory violations:
\begin{equation}
    \max_{\mathbf{X}} \; \mathcal{J}(\mathbf{X}) = \sum_{j=1}^M V_j \left( 1 - \frac{H_j^{\text{final}}(\mathbf{X})}{H_j^{\text{init}}} \right) - \sum_{k \in \mathcal{K}} C_k N_k^{\text{dispatched}}(\mathbf{X}) - w_{\text{pen}} \sum_{k \in \mathcal{K}} \max\left(0, \; N_k^{\text{dispatched}}(\mathbf{X}) - N_k^{\max}\right)
\end{equation}
subject to the physical flight clearance constraint in Eq.~(6) and non-negative integer bounds $S_j, D_j, R_j \in \mathbb{Z}_{\ge 0}$. Here, $N_k^{\text{dispatched}} = \sum_{j=1}^M X_{j, k}$ represents the total dispatched count for platform class $k$, $N_k^{\max} = 10$ is the available inventory ceiling per type ($30$ total platforms), and $w_{\text{pen}} = 100.0$ is the constraint violation penalty weight.

\section{Methodology}

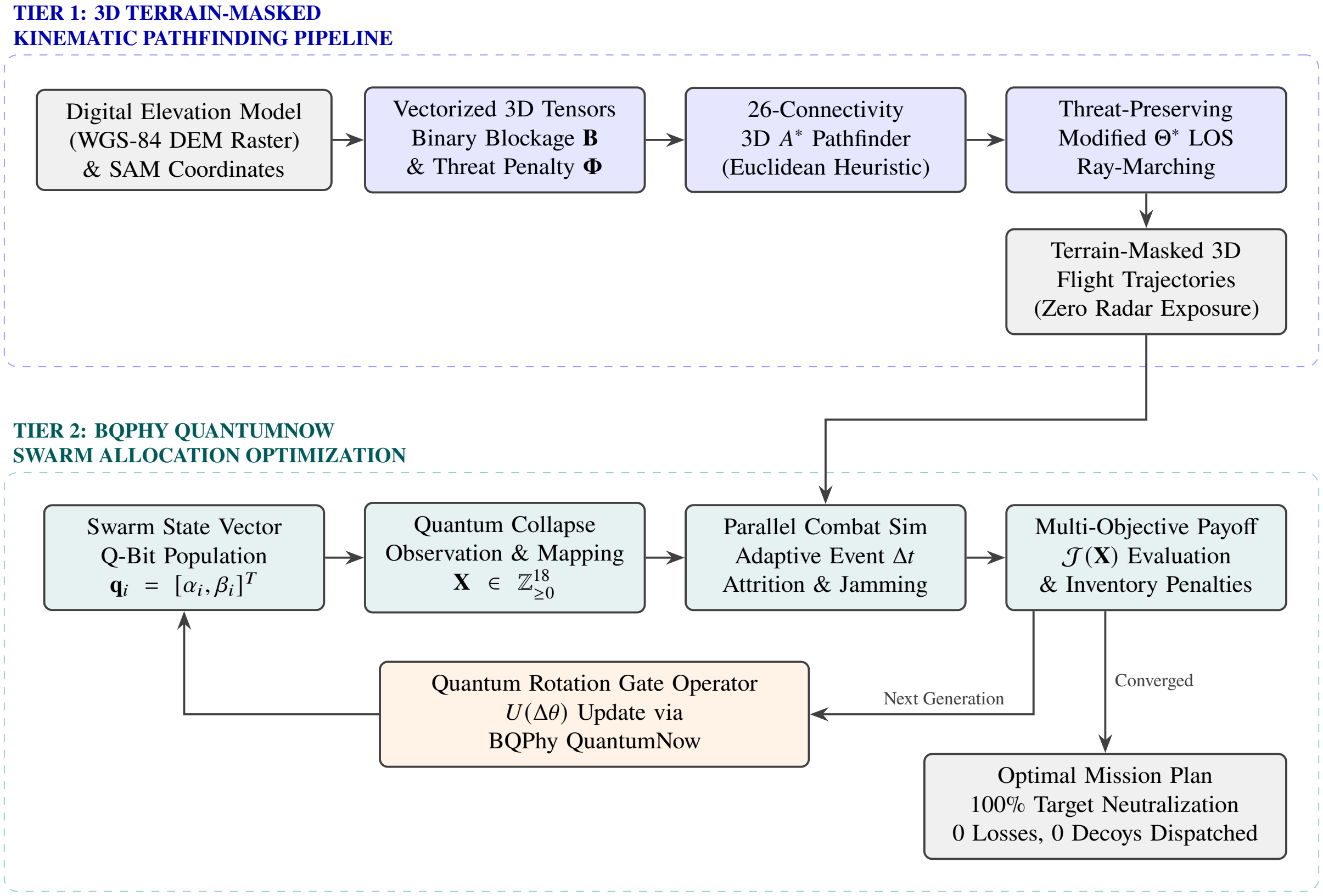
\begin{figure*}[h]
\centering
\resizebox{0.96\textwidth}{!}{%
\begin{tikzpicture}[
    box/.style={rectangle, draw=black!75, rounded corners=3pt, thick, align=center, font=\small, inner sep=5pt, minimum height=1.05cm},
    t1/.style={box, fill=blue!10, text width=3.4cm},
    t2/.style={box, fill=teal!10, text width=3.4cm},
    io/.style={box, fill=gray!12, text width=3.4cm},
    sub/.style={box, fill=orange!10, text width=5.4cm},
    arrow/.style={-{Stealth[length=2.5mm]}, thick, color=black!75},
    lbl/.style={font=\bfseries\footnotesize, color=blue!70!black, align=left},
    lbl2/.style={font=\bfseries\footnotesize, color=teal!70!black, align=left}
]

\node[io, text width=3.6cm] (dem) at (0, 5.2) {Digital Elevation Model\\(WGS-84 DEM Raster)\\\& SAM Coordinates};
\node[t1] (t1_grid) at (4.3, 5.2) {Vectorized 3D Tensors\\Binary Blockage $\mathbf{B}$\\\& Threat Penalty $\mathbf{\Phi}$};
\node[t1] (t1_astar) at (8.6, 5.2) {26-Connectivity\\3D $A^*$ Pathfinder\\(Euclidean Heuristic)};
\node[t1] (t1_theta) at (12.9, 5.2) {Threat-Preserving\\Modified $\Theta^*$ LOS\\Ray-Marching};
\node[io] (paths) at (12.9, 3.3) {Terrain-Masked 3D\\Flight Trajectories\\(Zero Radar Exposure)};

\draw[arrow] (dem) -- (t1_grid);
\draw[arrow] (t1_grid) -- (t1_astar);
\draw[arrow] (t1_astar) -- (t1_theta);
\draw[arrow] (t1_theta) -- (paths);

\node[t2] (t2_init) at (0, -0.4) {Swarm State Vector\\Q-Bit Population\\$\mathbf{q}_i = [\alpha_i, \beta_i]^T$};
\node[t2] (t2_samp) at (4.3, -0.4) {Quantum Collapse\\Observation \& Mapping\\$\mathbf{X} \in \mathbb{Z}_{\ge 0}^{18}$};
\node[t2] (t2_sim) at (8.6, -0.4) {Parallel Combat Sim\\Adaptive Event $\Delta t$\\Attrition \& Jamming};
\node[t2] (t2_eval) at (12.9, -0.4) {Multi-Objective Payoff\\$\mathcal{J}(\mathbf{X})$ Evaluation\\\& Inventory Penalties};

\draw[arrow] (t2_init) -- (t2_samp);
\draw[arrow] (t2_samp) -- (t2_sim);
\draw[arrow] (t2_sim) -- (t2_eval);

\node[sub] (t2_qieo) at (5.5, -2.5) {Quantum Rotation Gate Operator\\$U(\Delta \theta)$ Update via\\BQPhy QuantumNow};

\node[io, text width=4.5cm, anchor=north east] (final_out) at ($(t2_eval.south east)+(0,-1.9)$) {Optimal Mission Plan\\100\% Target Neutralization\\0 Losses, 0 Decoys Dispatched};

\draw[arrow] ($(t2_eval.south west)!0.2!(t2_eval.south)$) |- node[above, font=\scriptsize, pos=0.7] {Next Generation} (t2_qieo.east);
\draw[arrow] (t2_qieo.west) -| (t2_init.south);
\draw[arrow] (t2_eval.south -| final_out.north) -- node[right, font=\scriptsize] {Converged} (final_out.north);

\node[draw=blue!40, dashed, rounded corners=5pt, fit=(dem) (t1_theta) (paths) (final_out.east |- paths.south), inner sep=12pt] (tier1_box) {};
\node[lbl, anchor=south west] at (tier1_box.north west) {TIER 1: 3D TERRAIN-MASKED\\KINEMATIC PATHFINDING PIPELINE};

\node[draw=teal!40, dashed, rounded corners=5pt, fit=(t2_init) (t2_eval) (t2_qieo) (final_out) (dem.west |- t2_init.center), inner sep=12pt] (tier2_box) {};
\node[lbl2, anchor=south west] at (tier2_box.north west) {TIER 2: BQPHY QUANTUMNOW\\SWARM ALLOCATION OPTIMIZATION};

\coordinate (gapmid) at ($(tier1_box.south)!0.5!(tier2_box.north)$);
\draw[arrow] (paths.south) |- (gapmid -| t2_sim.north) -- (t2_sim.north);

\end{tikzpicture}%
}
\caption{End-to-end mission planning architecture combining vectorized 3D terrain-masked pathfinding (Tier 1) and parallel quantum-inspired swarm allocation (Tier 2).}
\label{fig:methodology_flowchart}
\end{figure*}

The mission planning framework operates through a two-tiered architecture that bridges spatial kinematics with discrete swarm allocation, as illustrated in the system flowchart in Figure~\ref{fig:methodology_flowchart}. Tier~1 executes vectorized 3D terrain-masked pathfinding to produce geometrically smoothed, threat-avoiding trajectories. Tier~2 takes these validated flight corridors and deploys BQPhy's QuantumNow solver to optimize the discrete platform allocation vector $\mathbf{X}$ across targets.

\subsection{Tier 1: Vectorized 3D Pathfinding and Threat-Preserving Smoothing}

Continuous spatial reasoning in high-relief mountainous topography incurs severe computational overhead if collision checks require continuous floating-point terrain interpolations. To enable rapid trajectory calculation, the continuous metric theater $W_{\text{grid}} \times H_{\text{grid}} \times z_{\max}$ is discretized into a uniform 3D lattice of dimensions $N_{\text{cols}} \times N_{\text{rows}} \times N_{\text{layers}}$ ($100 \times 100 \times 30$ voxels), yielding horizontal resolution $\Delta x \approx 274.8\text{ m}$, $\Delta y \approx 166.8\text{ m}$, and vertical resolution $\Delta z = 80.0\text{ m}$. 

Prior to discrete graph search, the planner precomputes two vectorized 3D tensors across the entire spatial lattice. First, a binary blockage lattice $\mathbf{B} \in \{0, 1\}^{N_{\text{cols}} \times N_{\text{rows}} \times N_{\text{layers}}}$ flags hard obstacles:
\begin{equation}
    \mathbf{B}(i, j, k) = \begin{cases} 1, & \text{if } z(k) < T(x(i), y(j)) + \delta_{\text{clearance}} \text{ or } (i, j) \in \text{MastCore} \\ 0, & \text{otherwise} \end{cases}
\end{equation}
where terrain elevations and vertical transmission mast footprints are marked as impenetrable. Second, a floating-point soft threat penalty tensor $\mathbf{\Phi} \in \mathbb{R}_{\ge 0}^{N_{\text{cols}} \times N_{\text{rows}} \times N_{\text{layers}}}$ precalculates cumulative SAM radar tracking exposures from Eq.~(8). Precomputing these tensors via vectorized NumPy stride operations reduces collision detection and threat cost lookups during discrete graph search from continuous transcendental functions to $O(1)$ memory buffer indexing.

Graph traversal is performed using a 26-connectivity 3D $A^*$ algorithm. Each voxel $(i, j, k)$ explores 26 neighboring voxels in horizontal, vertical, and diagonal orientations. The evaluation function balances kinematic flight distance with integrated radar threat penalties:
\begin{equation}
    f(n) = g(n) + h(n, \mathbf{p}_j^{\text{tgt}})
\end{equation}
\begin{equation}
    g(n) = g(\text{parent}) + \|\mathbf{p}_n - \mathbf{p}_{\text{parent}}\| \cdot \left( 1 + w_{\text{threat}} \mathbf{\Phi}(\mathbf{p}_n) \right)
\end{equation}
where $h(n, \mathbf{p}_j^{\text{tgt}}) = \|\mathbf{p}_n - \mathbf{p}_j^{\text{tgt}}\|$ is the standard Euclidean distance to the target, satisfying admissibility and guaranteeing cost-optimal paths on the discretized lattice. The scaling weight $w_{\text{threat}} = 50.0$ strongly deters path selection through active radar domes $\Omega_k$.

Standard 26-connectivity graph search produces metric distortion and artificial stair-stepping artifacts along grid diagonals. While post-hoc line-of-sight smoothing algorithms like Theta$^*$~\cite{nash2007theta} eliminate stair-stepping by connecting non-adjacent parent nodes, unconstrained geometric line checks are dangerous in military operations: a direct chord between two valley waypoints may cut directly through an elevated SAM radar dome that was successfully avoided by the underlying terrain-masked path.

To eliminate stair-stepping without compromising survivability, we implement a threat-preserving modified Theta$^*$ ray-marching algorithm. When testing line-of-sight between non-adjacent waypoints $\mathbf{p}_a$ and $\mathbf{p}_b$, the algorithm discretizes the candidate chord $\mathbf{p}(s) = (1-s)\mathbf{p}_a + s\mathbf{p}_b$ for $s \in [0, 1]$ at sub-meter intervals and enforces two simultaneous physical conditions: first, terrain clearance requires that every point along the chord must satisfy $z(s) \ge T(x(s), y(s)) + \delta_{\text{clearance}}$; second, threat perimeter preservation dictates that if neither endpoint $\mathbf{p}_a$ nor $\mathbf{p}_b$ lies within radar dome $\Omega_k$, the chord is strictly forbidden from intersecting $\Omega_k$:
\begin{equation}
    \min_{s \in [0, 1]} \|\mathbf{p}(s) - \mathbf{p}_k^{\text{SAM}}\| > R_k, \quad \forall k \in \{1, \dots, K\}
\end{equation}
If either constraint is violated, the shortcut chord is rejected and intermediate terrain-masked waypoints are preserved. Algorithm~\ref{alg:theta_star} details the threat-preserving line-of-sight ray-marching routine.

\begin{algorithm}[htbp]
\caption{Threat-Preserving Modified $\Theta^*$ Ray-Marching Line-of-Sight Check}
\label{alg:theta_star}
\begin{algorithmic}[1]
\REQUIRE Candidate segment endpoints $\mathbf{p}_a, \mathbf{p}_b \in \mathbb{R}^3$, elevation model $T(x, y)$, clearance $\delta_{\text{clearance}}$, threat perimeters $\Omega_k = (\mathbf{p}_k^{\text{SAM}}, R_k)$
\STATE $L \leftarrow \|\mathbf{p}_b - \mathbf{p}_a\|$
\STATE $N_{\text{steps}} \leftarrow \lceil L / \Delta s_{\text{step}} \rceil$ with step size $\Delta s_{\text{step}} = 10.0\text{ m}$
\FOR{$i = 0$ \TO $N_{\text{steps}}$}
    \STATE $s \leftarrow i / N_{\text{steps}}$
    \STATE $\mathbf{p} \leftarrow (1 - s)\mathbf{p}_a + s\mathbf{p}_b$
    \IF{$\mathbf{p}.z < T(\mathbf{p}.x, \mathbf{p}.y) + \delta_{\text{clearance}}$}
        \STATE \textbf{return} \FALSE{} \COMMENT{Ground clearance boundary violated}
    \ENDIF
    \FORALL{$k \in \{1, \dots, K\}$}
        \IF{$\mathbf{p}_a \notin \Omega_k$ \AND $\mathbf{p}_b \notin \Omega_k$}
            \IF{$\|\mathbf{p} - \mathbf{p}_k^{\text{SAM}}\| \le R_k$}
                \STATE \textbf{return} \FALSE{} \COMMENT{Candidate chord penetrates radar threat envelope}
            \ENDIF
        \ENDIF
    \ENDFOR
\ENDFOR
\STATE \textbf{return} \TRUE{} \COMMENT{Line-of-sight chord verified safe}
\end{algorithmic}
\end{algorithm}

\subsection{Tier 2: Quantum-Inspired Evolutionary Swarm Allocation}

Once Tier~1 computes terrain-masked trajectories for all target bases, Tier~2 resolves the non-convex integer allocation problem in Eq.~(13). Classical genetic algorithms often suffer from premature convergence when navigating high-dimensional discrete allocation vectors under non-linear combat penalties. To ensure robust global search across the integer allocation space $\mathbf{X} \in \mathbb{Z}_{\ge 0}^{18}$, we deploy the Quantum-Inspired Evolutionary Optimization (QIEO) algorithm within BQPhy's QuantumNow solver~\cite{BQPhy,QIEO}.

In QIEO, candidate solutions are represented probabilistically using quantum-inspired bit (Q-bit) amplitudes. A population of $P$ individuals is maintained, where each individual chromosome $\mathbf{q}_j$ is defined by a matrix of $n = 3M$ Q-bit pairs:
\begin{equation}
    \mathbf{q}_j = \begin{bmatrix} \alpha_{j, 1} & \alpha_{j, 2} & \dots & \alpha_{j, n} \\ \beta_{j, 1} & \beta_{j, 2} & \dots & \beta_{j, n} \end{bmatrix}, \quad j = 1, \dots, P
\end{equation}
where $\alpha_{j, i}$ and $\beta_{j, i}$ denote complex probability amplitudes satisfying the quantum normalization condition $|\alpha_{j, i}|^2 + |\beta_{j, i}|^2 = 1$. The state of each Q-bit encodes the probability amplitude of collapsing into a discrete platform allocation.

\pagebreak
At each generation, discrete allocation vectors $\mathbf{X}_j = [x_{j, 1}, \dots, x_{j, n}]^T$ are sampled from the Q-bit state. For each decision variable $i \in \{1, \dots, n\}$, a uniform pseudo-random number $r_i \sim \mathcal{U}(0, 1)$ is generated:
\begin{equation}
    x_{j, i} = \begin{cases} \text{round}\left( |\beta_{j, i}|^2 \cdot N_{k(i)}^{\max} \right), & \text{if } r_i > |\alpha_{j, i}|^2 \\ 0, & \text{otherwise} \end{cases}
\end{equation}
where $N_{k(i)}^{\max}$ denotes the upper inventory bound for the platform class corresponding to decision index $i$.

Following parallel fitness evaluation across available CPU/GPU cores, the best candidate solution $\mathbf{X}^* = [x_1^*, \dots, x_n^*]^T$ is identified. The Q-bit amplitudes of all individuals in the population are updated using a quantum rotation gate operator:
\begin{equation}
    \begin{bmatrix} \alpha_{j, i}' \\ \beta_{j, i}' \end{bmatrix} = \begin{bmatrix} \cos(\Delta \theta_{j, i}) & -\sin(\Delta \theta_{j, i}) \\ \sin(\Delta \theta_{j, i}) & \cos(\Delta \theta_{j, i}) \end{bmatrix} \begin{bmatrix} \alpha_{j, i} \\ \beta_{j, i} \end{bmatrix}
\end{equation}
where the rotation angle $\Delta \theta_{j, i} = s(\alpha_{j, i}, \beta_{j, i}) \cdot \Delta \theta_0$ rotates the probability vector toward the corresponding state of the global best solution $\mathbf{X}^*$. The rotation magnitude $\Delta \theta_0$ is dynamically scheduled between $0.01\pi$ and $0.05\pi$ radians, ensuring high population diversity during early exploration while focusing search around promising allocation basins during terminal convergence.

\section{Results and Discussion}

The integrated mission planning architecture was evaluated in an operational theater bounded by latitudes $\phi \in [34.45^\circ\text{N}, 34.60^\circ\text{N}]$ and longitudes $\lambda \in [73.90^\circ\text{E}, 74.20^\circ\text{E}]$ in Northern Kashmir ($27,483.3\text{ m} \times 16,679.2\text{ m}$, altitude ceiling $z_{\max} = 2400.0\text{ m}$ MSL). The defending force maintains $M = 6$ strategic installations totaling $750.0\text{ HP}$, defended by $K = 2$ SAM batteries (SAM West and SAM East) with spherical engagement radii $R_k = 2500.0\text{ m}$. The attacking force deploys from a forward staging base at $[34.47^\circ\text{N}, 74.04^\circ\text{E}]$ with 30 attritable drones (10 Strike, 10 Decoys, 10 Recon). Computations were executed on an Intel Core Ultra 7 155U processor (14 cores, 16 GB RAM) utilizing 13 parallel worker threads.

\begin{table}[htbp]
\centering
\caption{System Subsystem Execution Latencies}
\label{tab:benchmarks}
\begin{tabular}{lc}
\toprule
Subsystem Pipeline Phase & Runtime [s] \\
\midrule
Terrain Ingestion \& DEM Setup & $0.0005$ \\
Vectorized 3D Pathfinding (6 Targets) & $4.0631$ \\
Swarm Optimization (Pop: 30, Gen: 50) & $135.7203$ \\
\midrule
Total Mission Planning Latency & 139.7839 \\
\bottomrule
\end{tabular}
\end{table}

Table~\ref{tab:benchmarks} summarizes computational runtimes across all pipeline phases, resolving the complete mission workflow in 139.78 seconds. Trajectory generation across all six target routes required only 4.06 seconds ($\approx 0.68\text{ s}$ per path) via vectorized NumPy blockage and threat cost tensors, enabling 26-connectivity $A^*$ search and threat-preserving Theta$^*$ ray-marching in $O(1)$ lookup time. This compares favorably with existing 3D UAV trajectory planners in mountainous terrain: Foo et al.~\cite{foo2009path} reported that continuous B-spline particle swarm optimization requires tens of seconds per route to negotiate terrain obstacles, while Daniel et al.~\cite{daniel2010theta} showed that grid-based any-angle propagation eliminates artificial directional discretization bias without the heavy expansion overhead of sampling-based planners. Swarm allocation required 135.72 seconds, dominated by parallel event-driven combat evaluations across 50 generations of 30 candidate chromosomes.

\begin{table}[htbp]
\centering\small
\setlength{\tabcolsep}{4.5pt}
\caption{Tactical Damage Assessment and Optimized Swarm Allocation}
\label{tab:damage_report}
\begin{tabular}{lccccccr}
\toprule
Target Base & Location $(x, y, z)$ [m] & Value & Swarm $(S/D/R)$ & Final / Max HP & Cost & Status & Time [s] \\
\midrule
HQ Command & $(3847, 14177, 524)$ & $4.0$ & $3 / 0 / 0$ & $0.0 / 180.0$ ($100\%$) & $32$ & Destroyed & $602.28$ \\
Radar Hub & $(12642, 13343, 1692)$ & $1.8$ & $0 / 0 / 3$ & $0.0 / 100.0$ ($100\%$) & $27$ & Destroyed & $213.23$ \\
Ammo Depot & $(1649, 11675, 989)$ & $2.2$ & $2 / 0 / 0$ & $0.0 / 120.0$ ($100\%$) & $26$ & Destroyed & $553.54$ \\
Supply Base & $(15940, 12509, 935)$ & $1.5$ & $2 / 0 / 0$ & $0.0 / 90.0$ ($100\%$) & $21$ & Destroyed & $374.26$ \\
Artillery Battery & $(26384, 13009, 580)$ & $2.0$ & $1 / 0 / 2$ & $0.0 / 110.0$ ($100\%$) & $20$ & Destroyed & $613.94$ \\
Helipad Outpost & $(18139, 14177, 1184)$ & $2.5$ & $2 / 0 / 0$ & $0.0 / 150.0$ ($100\%$) & $25$ & Destroyed & $461.62$ \\
\midrule
Total & — & 14.0 & 10 / 0 / 5 & 0.0 / 750.0 (100\%) & 151 & 6 / 6 destroyed & — \\
\bottomrule
\end{tabular}
\end{table}

Table~\ref{tab:damage_report} details the post-engagement tactical damage assessment. The QIEO solver converged on an allocation destroying all six targets (100\% objective neutralization) while expending only 15 of 30 platforms (10 Strike, 0 Decoy, 5 Recon), satisfying inventory bounds and consuming 151 procurement credits. Target-by-target analysis demonstrates tactical specialization based on platform speed and payload yield. HQ Command (180 HP, Value 4.0) received three kinetic Strike UAVs, delivering concentrated warhead mass to neutralize the bunker in 602.28 seconds. Conversely, the Radar Hub (100 HP, Value 1.8), situated on a forward ridge at 1692 m MSL, was targeted exclusively by three armed Recon micro-munitions. Cruising at 50 m/s ($2.5\times$ faster than strike platforms), the reconnaissance wave neutralized the sensor node in 213.23 seconds, achieving the fastest kill in theater and blinding hostile early warning during the opening attack phase. For the Artillery Battery (110 HP, Value 2.0), the optimizer formed a mixed wave of one Strike UAV and two Recon platforms, neutralizing the target in 613.94 seconds while minimizing inventory expenditure. This autonomous multi-role specialization echoes cooperative assignment principles established by Beard et al.~\cite{beard2002coordinated} and Zhen et al.~\cite{zhen2018cooperative}, leveraging platform heterogeneity to stagger arrivals and disrupt defensive reaction cycles.

\begin{table}[htbp]
\centering
\caption{Drone Transit Outcomes by Platform Type}
\label{tab:drone_survival}
\begin{tabular}{lcccc}
\toprule
Platform Classification & Dispatched & Arrived & Shot Down & Survival Rate \\
\midrule
Strike UAV & 10 & 10 & 0 & 100.0\% \\
Decoy Jammer & 0 & 0 & 0 & 100.0\% \\
Recon Munition & 5 & 5 & 0 & 100.0\% \\
\midrule
Overall Swarm & 15 & 15 & 0 & 100.0\% \\
\bottomrule
\end{tabular}
\end{table}

\begin{table}[htbp]
\centering
\caption{SAM Air Defense Threat Engagement Status}
\label{tab:sam_status}
\begin{tabular}{lcccc}
\toprule
Threat Battery & Position $(X, Y)\text{ [m]}$ & Base Lethality & Min Eff. & Jamming Efficacy \\
\midrule
SAM West & $(7768, 11964)$ & $1.50\text{ HP/s}$ & $1.50\text{ HP/s}$ & 0.0\% (Unattacked) \\
SAM East & $(21931, 12464)$ & $2.00\text{ HP/s}$ & $2.00\text{ HP/s}$ & 0.0\% (Unattacked) \\
\bottomrule
\end{tabular}
\end{table}

Tables~\ref{tab:drone_survival} and~\ref{tab:sam_status} present platform survivability and air-defense engagement analytics. Across all 15 dispatched aircraft, zero platforms were intercepted, yielding a 100\% mission survival rate. Crucially, the QIEO solver autonomously identified that active electronic warfare decoy jammers were completely redundant ($D_j = 0 \; \forall j$), maintaining 100\% decoy inventory in reserve. This emergent behavior stems directly from the coupling between Tier~1 pathfinding and Tier~2 allocation. In conventional weapon-target assignment formulations (e.g., Kline et al.~\cite{kline2019weapon}), air defense suppression models are required to allocate escort jammers or expendable decoys to suppress radar tracking envelopes, because unshielded direct-line trajectories inevitably penetrate radar detection zones. However, fundamental radar propagation physics (Skolnik~\cite{skolnik2008radar}) dictates that microwave tracking radars require clear line-of-sight and cannot penetrate opaque geological massifs. Because Tier~1's threat-preserving $\text{Theta}^*$ routes navigated natural valley depressions that remained entirely behind terrain ridgelines relative to SAM West and SAM East, hostile radars never established line-of-sight tracking. As a consequence, SAM batteries remained unattacked and inflicted zero damage. The quantum-inspired optimizer recognized that allocating decoy jammers ($C_{\text{decoy}} = 6\text{ credits}$) yielded no marginal reduction in attrition, thereby saving substantial procurement resources and preserving 50\% of the total swarm inventory for follow-on sorties. This capability of the Q-bit rotation gate operator in QuantumNow to rapidly balance exploration and exploitation across rugged, discrete landscapes aligns with recent findings on weapon allocation by Kumar et al.~\cite{kumar2026quantum}, which demonstrated that quantum-inspired evolutionary algorithms consistently outpace classical integer metaheuristics in mission-critical defensive allocation.

The primary operational advantage of this architecture is its ability to exploit physical terrain masking to eliminate electronic warfare expenditure while guaranteeing deterministic collision avoidance and sub-2.5-minute mission planning. However, realistic operational trade-offs and limitations must be acknowledged. First, the threat modeling assumes spherical free-space propagation for radar. In actual combat environments, radar detection involves complex multipath reflections, atmospheric ducting, and diffraction over knife-edge ridges (Skolnik~\cite{skolnik2008radar}), which could create localized radar leakage into valley floors. Second, the framework operates as an offline centralized pre-mission planner. It relies on high-confidence pre-mission intelligence on SAM battery locations; unanticipated mobile pop-up air defense units that appear after launch cannot be evaded without onboard reactive replanning. Finally, while 3D pathfinding scales in $O(1)$ lookup time, event-driven combat simulation scales quadratically with swarm size $O(N_{\text{drones}} \cdot N_{\text{threats}})$, which may require GPU-accelerated simulation kernels for ultra-large swarms exceeding hundreds of platforms.

\section{Conclusions and Future Work}

This paper demonstrated a unified, end-to-end computational framework that tightly bridges 3D terrain-masked trajectory pathfinding with quantum-inspired multi-objective swarm allocation for SEAD missions in high-relief mountainous topography. By synthesizing continuous WGS-84 digital elevation model ingestion, 26-connectivity vectorized $A^*$ pathfinding, and threat-constrained modified Theta$^*$ any-angle line-of-sight ray-marching, the pathfinder deterministically identified low-altitude ingress corridors shielded by mountain defilades. Coupling this trajectory pipeline with the Quantum-Inspired Evolutionary Optimization (QIEO) algorithm within BQPhy's QuantumNow solver resolved the joint non-convex integer allocation problem in 139.78 seconds on standard multi-core hardware. Crucially, the optimization engine autonomously identified the tactical synergy between physical terrain masking and payload conservation, recognizing that low-altitude ridgeline occlusion rendered active electronic warfare decoy jammers redundant. Consequently, the framework achieved 100\% objective neutralization across all six fortified enemy installations with zero platform attrition while deploying only 15 platforms out of the 30-aircraft inventory, preserving 50\% of the swarm's combat mass for follow-on sorties.

Future operational extensions will address the primary limitations identified in this study by incorporating high-fidelity electromagnetic propagation and decentralized in-flight autonomy. First, the radar detection formulation will be extended beyond free-space spherical envelopes to incorporate anisotropic radar cross-section (RCS) aspect dependence, knife-edge terrain diffraction, and atmospheric attenuation. Second, to overcome the vulnerability of offline planning against pop-up or mobile air defense threats, we will integrate decentralized multi-agent reinforcement learning (MARL) architectures, such as multi-agent proximal policy optimization (MAPPO), enabling individual aircraft to execute autonomous tactical evasive maneuvers and dynamic replanning in GPS-degraded communication environments. Finally, the generated 3D trajectories will undergo hardware-in-the-loop (HIL) experimental validation by coupling the planner to ROS 2 and Gazebo physics environments utilizing PX4 autopilot flight controllers under simulated turbulent alpine micro-weather boundary conditions.

\bibliography{references}

\end{document}